\documentclass[11pt]{article}
\usepackage[letterpaper,margin=1in]{geometry}
\usepackage{iftex}
\ifXeTeX
\usepackage{fontspec}
\else
\usepackage[T1]{fontenc}\usepackage{newtxtext,newtxmath}

\fi
\usepackage{amsmath,amssymb}
\usepackage{booktabs,multirow}
\usepackage{xcolor}
\usepackage{graphicx}
\usepackage{microtype}
\usepackage{url}
\usepackage[square,authoryear]{natbib}
\usepackage[font=small,labelfont=bf]{caption}
\usepackage{pgfplots}
\pgfplotsset{compat=1.17}
\usetikzlibrary{positioning,arrows.meta,shapes.geometric}
\usepackage[hidelinks]{hyperref}

\newcommand{\ark}{Ark}

\begin{document}
\noindent\includegraphics[height=11mm]{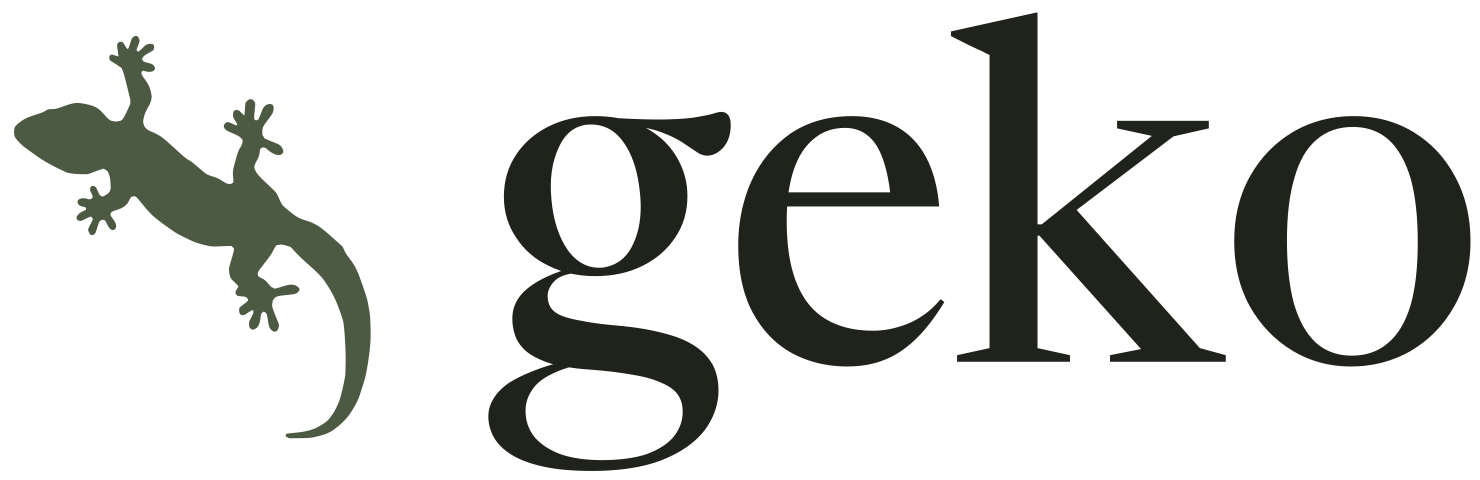}\\[0mm]
\textcolor{gray}{\rule{\textwidth}{0.6pt}}
\vspace{6mm}
\begin{center}
\rule{\textwidth}{1.5pt}\\[12pt]
{\LARGE\scshape Keep or Fold? Routed Memory in a Small Speech Encoder,\\[4pt] and Two Pitfalls of Small Architecture Comparisons}\\[10pt]
\rule{\textwidth}{1.5pt}\\[16pt]
{\scshape Preprint}\\[16pt]
{\large\bfseries Amirlan Kalmukhan}\\[3pt]
geko\\[10pt]
December 2026
\end{center}
\vspace{8pt}
\begin{center}{\large\scshape\bfseries Abstract}\end{center}
\begin{quote}
Routed memory lets a sequence layer decide, token by token, whether to keep a token in an exact key-value cache or fold it into a fixed-size recurrent state. We test it in speech recognition with five CTC encoders of about 29M parameters, trained identically for 12,000 steps on 100 hours of speaker-filtered Kazakh: a bidirectional Transformer and Conformer, a causal Conformer, and the causal Conformer with its attention replaced by \ark{} routed memory or by Mamba-2. All are far from converged: the models that trained have roughly three to four times the 15.6\% word error rate (WER) published for this corpus. We registered the protocol before training, but the registered accuracy test gave no usable answer, so the comparison we report is post hoc. Against the causal Conformer it replaces, the tested routed-memory configuration raised KSC2 Test WER from 65.8\% to 68.7\% at 12,000 steps (paired bootstrap 95\% intervals of the difference, one per seed: 2.3--2.9 and 3.0--3.6 points). At approximately matched logged compute (seed 0: its checkpoint at 0.315 GPU-hours against the Conformer's final 0.319) it was at 80.8\% against 65.7\%. The registered efficiency test also failed in both modes: each memory or throughput gain came with a loss on the other measure. We ran no fixed-ratio control, so the gap may come from folding 90\% of frames rather than from learned routing. We report two pitfalls of small comparisons, one with a fix: a speaker filter that removes 99.998\% of training data through multiple comparisons, repaired by a pseudo-speaker centroid test, and a seed-spread tie margin that stops discriminating when one run fails.
\end{quote}
\noindent\textbf{\textit{Keywords}}\quad speech recognition $\cdot$ routed memory $\cdot$ state-space models $\cdot$ CTC $\cdot$ evaluation methodology

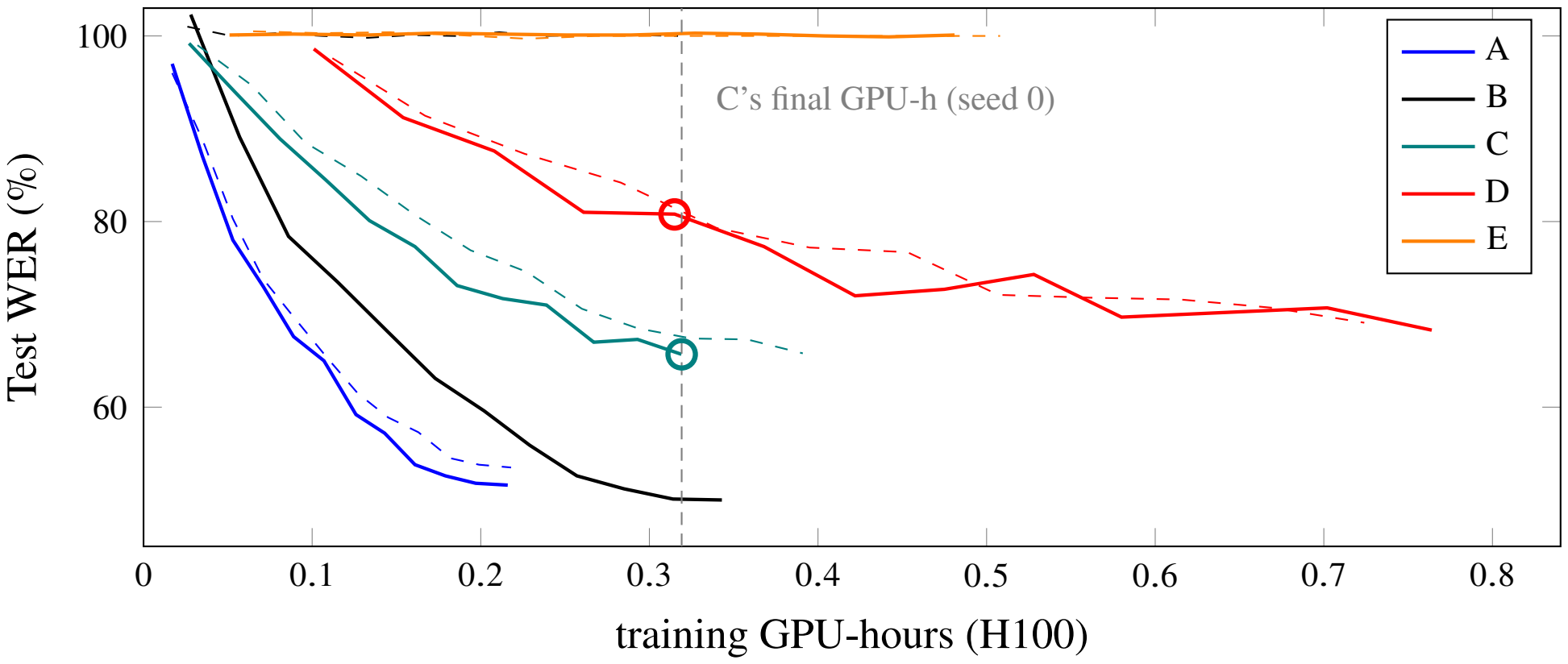
\begin{figure}[!t]
\centering
\begin{tikzpicture}
\begin{axis}[width=0.8\textwidth,height=6cm,xlabel={training GPU-hours (H100)},ylabel={Test WER (\%)},
 xmin=0,ymin=45,ymax=103,legend style={font=\scriptsize,at={(0.98,0.98)},anchor=north east},
 tick label style={font=\scriptsize},label style={font=\small}]
\addplot[blue,thick] coordinates {(0.017,97.0)(0.035,87.0)(0.053,78.0)(0.071,73.0)(0.089,67.6)(0.107,65.0)(0.126,59.2)(0.143,57.2)(0.161,53.8)(0.179,52.6)(0.197,51.8)(0.216,51.6)}; \addlegendentry{A}
\addplot[blue,dashed,forget plot] coordinates {(0.017,96.0)(0.035,88.8)(0.053,80.3)(0.071,73.8)(0.090,69.5)(0.109,65.3)(0.127,61.5)(0.145,58.9)(0.163,57.3)(0.182,54.5)(0.199,53.8)(0.218,53.5)};
\addplot[black,thick] coordinates {(0.028,102.3)(0.057,89.1)(0.086,78.4)(0.115,73.5)(0.145,68.1)(0.173,63.1)(0.202,59.6)(0.229,55.9)(0.257,52.6)(0.285,51.2)(0.314,50.1)(0.343,50.0)}; \addlegendentry{B}
\addplot[black,dashed,forget plot] coordinates {(0.026,101.0)(0.052,100.0)(0.079,100.3)(0.106,100.0)(0.133,99.8)(0.159,100.1)(0.185,100.0)(0.211,100.4)(0.237,100.0)(0.264,100.1)(0.290,100.1)(0.317,100.0)};
\addplot[teal,thick] coordinates {(0.027,99.2)(0.054,94.0)(0.081,88.9)(0.108,84.5)(0.134,80.1)(0.161,77.3)(0.186,73.1)(0.213,71.7)(0.239,71.0)(0.267,67.0)(0.293,67.3)(0.319,65.7)}; \addlegendentry{C}
\addplot[teal,dashed,forget plot] coordinates {(0.032,99.0)(0.064,94.7)(0.096,88.5)(0.129,84.9)(0.161,80.7)(0.194,76.9)(0.227,74.6)(0.260,70.6)(0.293,68.5)(0.325,67.4)(0.358,67.3)(0.391,65.8)};
\addplot[red,thick] coordinates {(0.101,98.6)(0.154,91.2)(0.208,87.6)(0.261,81.0)(0.315,80.8)(0.368,77.3)(0.422,72.0)(0.475,72.7)(0.528,74.3)(0.580,69.7)(0.702,70.7)(0.764,68.3)}; \addlegendentry{D}
\addplot[red,dashed,forget plot] coordinates {(0.112,97.6)(0.167,91.4)(0.226,87.3)(0.283,84.2)(0.340,79.3)(0.395,77.2)(0.453,76.7)(0.507,72.1)(0.561,71.8)(0.615,71.6)(0.670,70.7)(0.724,69.1)};
\addplot[orange,thick] coordinates {(0.051,100.1)(0.089,100.2)(0.133,100.1)(0.173,100.3)(0.212,100.2)(0.251,100.1)(0.289,100.1)(0.327,100.3)(0.365,100.2)(0.404,100.0)(0.442,99.9)(0.481,100.1)}; \addlegendentry{E}
\addplot[orange,dashed,forget plot] coordinates {(0.065,100.5)(0.105,100.3)(0.146,100.4)(0.186,100.1)(0.227,99.7)(0.268,100.0)(0.308,100.0)(0.348,100.0)(0.389,100.0)(0.429,100.0)(0.468,100.0)(0.508,100.0)};
\addplot[only marks,mark=o,mark size=3.2pt,very thick,teal,forget plot] coordinates {(0.319148,65.6978)};
\addplot[only marks,mark=o,mark size=3.2pt,very thick,red,forget plot] coordinates {(0.314944,80.7672)};
\draw[densely dashed,gray] (axis cs:0.319148,45) -- (axis cs:0.319148,103);
\node[font=\scriptsize,gray,anchor=west] at (axis cs:0.33,93) {C's final GPU-h (seed 0)};
\end{axis}
\end{tikzpicture}
\caption{Test WER against logged training GPU-hours (H100). Circles mark the matched-compute pair of Table~\ref{tab:eqc} for seed 0: C's final checkpoint (0.319 GPU-h, 65.7\%) and D's last checkpoint at or below that budget (step 5,000, 0.315 GPU-h, 80.8\%); the match is approximate. Within the compute range both rows logged, each D checkpoint is above C's interpolated WER. Solid: seed 0; dashed: seed 1.}
\label{fig:gpuh}
\end{figure}

% ------------------------------------------------------------------
\section{Introduction}

Speech encoders are built from three families of sequence mixers. Self-attention keeps every past frame and compares the current frame with all of them; its memory and compute grow with the recording~\citep{vaswani2017attention,gulati2020conformer}. Recurrent and state-space layers fold the past into a state of fixed size, so memory per step is constant, at the cost of exact recall~\citep{katharopoulos2020transformers,gu2024mamba,dao2024transformers}. Hybrids interleave the two at a fixed ratio chosen by the designer~\citep{de2024griffin,lieber2024jamba,ren2025samba}.

Routed memory makes that choice per token. \ark{}~\citep{bick2026ark} routes each incoming key-value pair either to an exact softmax cache or to a linear-attention state, with a learned router held to a budget of exact tokens. Speech looks like a natural fit. Most frames are redundant with their neighbours, and long recordings (lectures, meetings, broadcasts) are where full attention becomes expensive. \ark{} was introduced and evaluated on causal language modelling~\citep{bick2026ark}. We found no speech evaluation of \ark{}, or of per-token routing between an exact cache and a recurrent state, in a search of arXiv, Semantic Scholar, GitHub and Hugging Face on 16 December 2026 (queries in Appendix~\ref{app:search}; Google Scholar could not be queried automatically).

We ask a narrow question: in a speech encoder of fixed size, trained identically, does replacing attention with routed memory keep accuracy and buy efficiency on long inputs? We fixed the rows, the training recipe, the metrics and a decision rule, hashed the protocol before the first training step, and logged every deviation with a timestamp before seeing the affected results. The registered accuracy test did not discriminate between rows (Section~\ref{sec:decision}), so the comparison we report, routed memory against its own causal control, is post hoc.

Our contributions:
\begin{itemize}\setlength\itemsep{0pt}
\item A matched comparison of five CTC encoders of about 29M parameters on 100\,h of Kazakh (KSC2~\citep{mussakhojayeva2022ksc2}). It reports short-clip accuracy with paired tests, full-sequence and windowed decoding of 5--30 minute recordings (a test of length generalisation), streaming memory and throughput on an H100 with the reference implementations, and training cost.
\item The routed-memory result, without a fixed-ratio control. Against its own causal Conformer control, routed memory raised WER by 2.9 points absolute and cost 2.1$\times$ the training GPU-hours. It did not fix full-sequence decoding of long recordings. Its streaming memory at 30\,min was 37\% lower, with a reference decode loop that ran 30$\times$ slower; we treat the throughput gap as a property of that implementation, not of routing (Section~\ref{sec:results}).
\item Two method findings that apply beyond this study. First, label-free speaker filtering by maximum similarity against every test utterance removes almost all training data, through multiple comparisons; a pseudo-speaker centroid test fixes this (Section~\ref{sec:split}). Second, a pre-registered tie margin based on seed spread degenerates when one seed fails to train (Section~\ref{sec:decision}).
\end{itemize}

% ------------------------------------------------------------------
\section{Related work}
\textbf{Encoders for ASR.} Transformer~\citep{vaswani2017attention} and Conformer~\citep{gulati2020conformer} encoders dominate CTC and transducer ASR; Fast Conformer~\citep{rekesh2023fast} reduces their cost with downsampling and limited-context attention for long audio. Streaming variants keep a cache of past frames~\citep{shi2020emformer,noroozi2023stateful}.

\textbf{State-space and linear mixers in ASR.} Mamba~\citep{gu2024mamba} and Mamba-2~\citep{dao2024transformers} have been tested as speech encoders, with mixed results relative to attention~\citep{zhang2024mamba,miyazaki2024exploring,gao2024speech,fang2025mamba,ali2025mlma}. Hybrids that fix the ratio of recurrent to attention layers have also been built for speech~\citep{shan2024augmenting,honda2024efficient}. The closest to our setting, E-Gaborformer~\citep{krakowski2026gabor}, is a causal encoder with three Gated DeltaNet-2 layers per sliding-window attention layer. It reports runs that never left the initial CTC plateau, which matches what we saw for Mamba-2 and one Conformer seed.

\textbf{Hybrid and routed memory.} Linear attention~\citep{katharopoulos2020transformers} folds the past into a fixed state. Griffin, Jamba and Samba interleave recurrent and attention layers at a designer-chosen ratio~\citep{de2024griffin,lieber2024jamba,ren2025samba}. Other work mixes memories inside a layer~\citep{mcdermott2025lola,du2025mom,irie2025blending}. Raven routes tokens to a sparse memory~\citep{afzal2026raven}, and \ark{}~\citep{bick2026ark} routes each key-value pair to an exact cache or a linear state under a budget. Both were evaluated on text; our search found no speech evaluation of per-token routing.

\textbf{Long-form ASR.} Long recordings are usually decoded in chunks or windows, because encoders trained on short segments degrade on longer input~\citep{narayanan2019recognizing,chiu2019comparison}. Our long-recording results show the same failure.

\textbf{CTC dynamics and evaluation practice.} CTC training passes through a blank-dominated phase before it emits labels~\citep{graves2006connectionist,zeyer2021why}. Benchmark variance across seeds and data orderings can exceed reported gains~\citep{bouthillier2021accounting}. Pre-registration has been proposed for machine learning and NLP~\citep{nosek2018preregistration,bertinetto2021neurips,vanmiltenburg2021preregistering}. We report one pre-registered comparison, including where its rule failed.

\section{Study design}
\label{sec:design}

\subsection{Question and criteria}
The protocol fixed two criteria for routed memory before training.
\textbf{(H1) Accuracy:} the routed-memory row ties or beats the bidirectional Conformer at every length (short clips, 5, 15, 30\,min), on final-step greedy WER averaged over seeds.
\textbf{(H2) Efficiency:} it shows a clear, repeatable advantage in batch-1 inference peak memory or throughput, and is not worse beyond run-to-run variance on the other measure. The comparator is the bidirectional Conformer in full-sequence mode, and the causal Conformer in streaming mode.
Section~\ref{sec:decision} gives the operational definitions and the three-way rule over routed memory, state-space and attention.

\subsection{Encoders}
All rows share one harness (Figure~\ref{fig:shell}, Table~\ref{tab:models}):
\begin{itemize}\setlength\itemsep{0pt}
\item \textbf{Frontend:} 80-dimensional log-mel features with global mean-variance normalisation, then two stride-2 Conv2d layers to 40\,ms frames.
\item \textbf{Blocks:} a stack of blocks, then a CTC output layer over 43 characters plus blank~\citep{graves2006connectionist}.
\item \textbf{Regularisation:} dropout 0.1 on every residual branch.
\item \textbf{Positions:} rotary position embeddings in every attention row~\citep{su2024roformer}.
\end{itemize}

The rows differ only in their blocks:
\begin{itemize}\setlength\itemsep{0pt}
\item \textbf{A} is a pre-norm Transformer encoder.
\item \textbf{B} is a Conformer~\citep{gulati2020conformer} with a depthwise convolution of kernel 31.
\item \textbf{C} is B with a causal attention mask, causal convolutions and a left-padded frontend; nothing else differs.
\item \textbf{D} is C with the attention module replaced by the reference \ark{} layer, with its default settings.
\item \textbf{E} is C with the attention module replaced by Mamba-2~\citep{dao2024transformers} with its published defaults. Its feed-forward width is reduced to 828 to keep parameters matched.
\end{itemize}
Parameter counts are within 0.7\% of one another.

\begin{figure}[t]
\centering
\begin{tikzpicture}[node distance=4mm and 5mm,>=Stealth,box/.style={draw,rounded corners=2pt,align=center,font=\small,minimum height=10mm,fill=#1},box/.default=gray!8]
\node[box] (in) {16\,kHz\\audio};
\node[box,right=of in] (fe) {80-dim log-mel\\global CMVN};
\node[box,right=of fe] (sub) {2$\times$Conv2d\\stride 2, 40\,ms};
\node[box=blue!10,right=of sub,minimum width=27mm] (blk) {$L\times$ block\\\textbf{mixer slot}};
\node[box,right=of blk] (ctc) {CTC head\\43 chars + blank};
\draw[->] (in)--(fe); \draw[->] (fe)--(sub); \draw[->] (sub)--(blk); \draw[->] (blk)--(ctc);
\node[below=7mm of blk,align=left,font=\footnotesize,draw,dashed,rounded corners=2pt,inner sep=5pt] (rows) {%
\textbf{A}\; bidirectional self-attention (Transformer block)\\
\textbf{B}\; bidirectional self-attention + convolution (Conformer block)\\
\textbf{C}\; B with causal attention and causal convolution\\
\textbf{D}\; C with \ark{} routed memory in place of attention\\
\textbf{E}\; C with Mamba-2 in place of attention};
\draw[->,dashed] (rows.north)--(blk.south);
\end{tikzpicture}
\caption{The shared encoder. The rows differ only in the block's sequence mixer; the frontend, output layer, parameter budget (about 29M) and training recipe are identical.}
\label{fig:shell}
\end{figure}
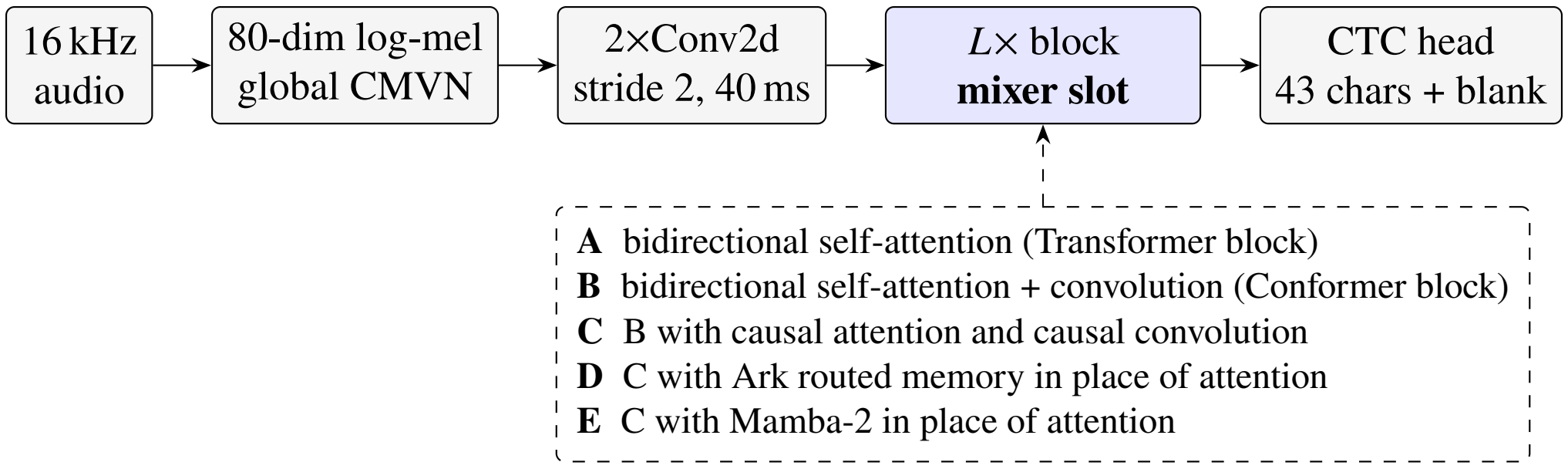

\begin{figure}[t]
\centering
\begin{tikzpicture}[>=Stealth,font=\small]
\foreach \i/\c in {1/teal!20,2/teal!20,3/orange!55,4/teal!20,5/teal!20,6/teal!20,7/teal!20,8/orange!55,9/teal!20,10/teal!20}
  \node[draw,minimum size=5mm,fill=\c] (t\i) at (0.7*\i,0) {};
\node[left=2mm of t1,font=\footnotesize,align=right] {key-value pairs\\$(k_s,v_s)$, $s\le t$};
\node[draw,diamond,aspect=2.2,fill=gray!10,font=\footnotesize,inner sep=1pt] (r) at (3.85,-1.45) {router};
\draw[->] (3.85,-0.35) -- (r);
\node[draw,rounded corners=2pt,fill=orange!25,align=center] (kv) at (0.9,-3.0) {\textbf{keep}: exact KV cache\\softmax over kept pairs\\($\approx$10\% of frames)};
\node[draw,rounded corners=2pt,fill=teal!15,align=center] (st) at (6.8,-3.0) {\textbf{fold}: recurrent state $S_t$\\linear attention, fixed size\\($\approx$90\% of frames)};
\draw[->] (r) -- (kv); \draw[->] (r) -- (st);
\node[draw,rounded corners=2pt,fill=gray!8,align=center] (o) at (3.85,-4.7) {output $o_t$: one forget gate and one normaliser over both memories (Eq.~\ref{eq:ark})};
\draw[->] (kv) -- (o); \draw[->] (st) -- (o);
\end{tikzpicture}
\caption{Routed memory (\ark{}). A learned router sends each key-value pair either to an exact cache or into a fixed-size linear-attention state; an auxiliary budget holds the folded fraction near 0.9. In our runs it stayed between 0.893 and 0.901 from step 3,000.}
\label{fig:route}
\end{figure}
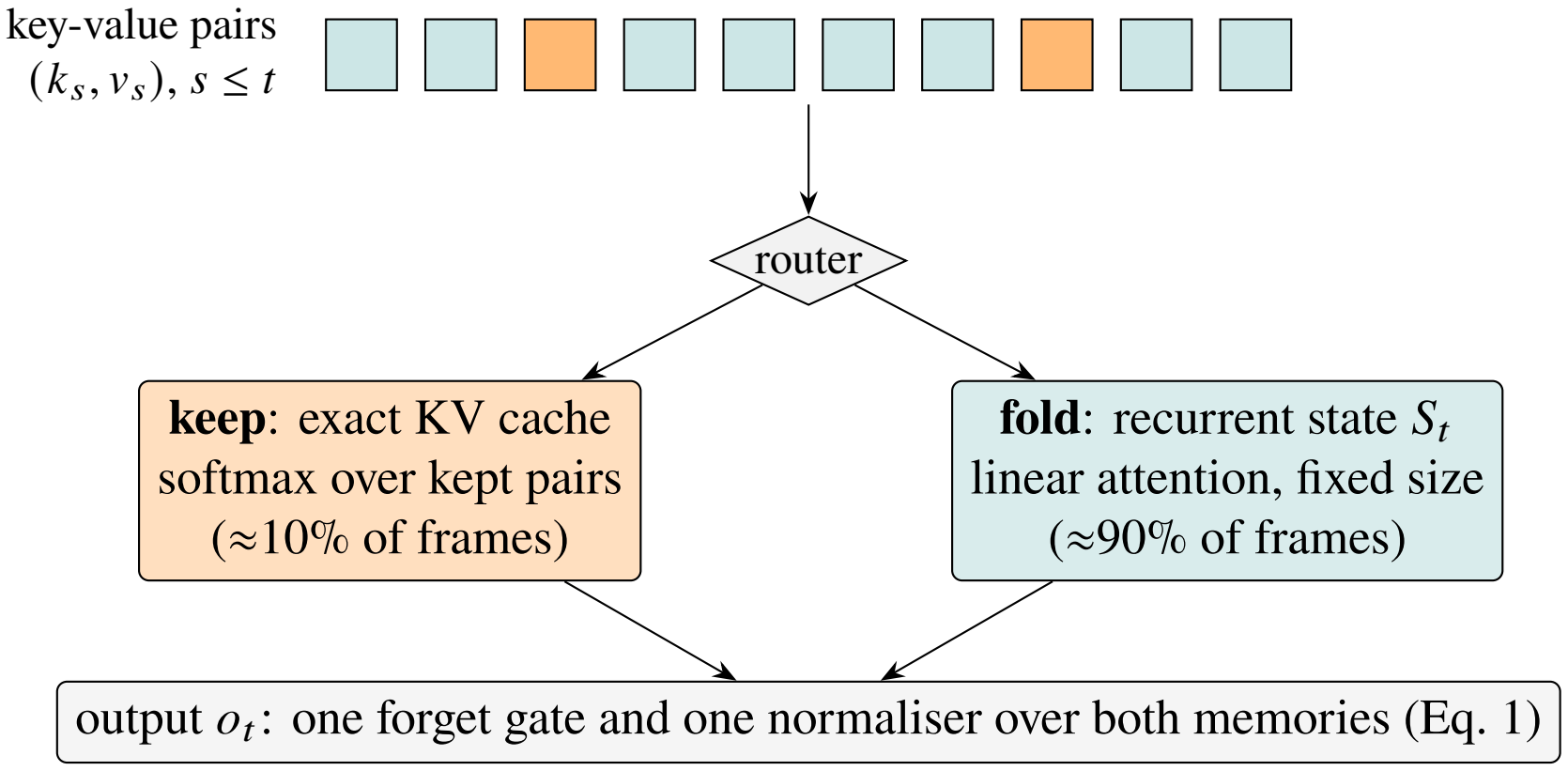
\begin{table}[t]
\centering\small
\caption{Encoders compared. All rows: shared frontend, 43-character CTC output, about 29M parameters. Width $d$, depth $L$.}
\label{tab:models}
\setlength\tabcolsep{3pt}
\begin{tabular}{@{}llrrr@{}}
\toprule
Row & Mixer & $d$ & $L$ & Params \\
\midrule
A & MHSA, bidirectional (Transformer) & 384 & 15 & 29,095,468 \\
B & MHSA, bidirectional (Conformer) & 256 & 18 & 29,262,380 \\
C & MHSA, causal (Conformer) & 256 & 18 & 29,262,380 \\
D & \ark{} routed memory, in C & 256 & 18 & 29,268,176 \\
E & Mamba-2, in C & 256 & 18 & 29,278,796 \\
\bottomrule
\end{tabular}
\end{table}

\paragraph{Routed memory.}
Schematically, for query $q_t$ and past key-value pairs $(k_s, v_s)$, $s \le t$, the router assigns each pair to an exact set $\mathcal{E}_t$ or a folded set $\mathcal{F}_t$, and the layer outputs
\begin{equation}
o_t = \frac{\sum_{s\in\mathcal{E}_t} g_{t,s}\, e^{q_t^\top k_s} v_s + \phi(q_t)^\top S_t}
{\sum_{s\in\mathcal{E}_t} g_{t,s}\, e^{q_t^\top k_s} + \phi(q_t)^\top z_t},
\label{eq:ark}
\end{equation}
where the folded pairs enter only through the state $S_t = \sum_{s\in\mathcal{F}_t} g_{t,s}\,\phi(k_s) v_s^\top$ and its normaliser $z_t$. Here $g_{t,s}$ is a forget-gate decay shared by both memories, and $\phi(x) = 1 + \mathrm{elu}(x)$. The router is trained with an auxiliary alignment loss against full attention and a budget that targets a folded fraction of 0.9. We use the reference implementation unchanged, including its kernels and auxiliary losses, and refer to~\citet{bick2026ark} for the exact formulation (Figure~\ref{fig:route}).

\subsection{Data and speaker filtering}
\label{sec:split}
\paragraph{Corpus.} We use KSC2~\citep{mussakhojayeva2022ksc2}. Training data is drawn from its Train folder (627,824 utterances, 1,163.4\,h). We evaluate on all 9,351 utterances of its Test set (15.95\,h, 104,244 words, six domains). The KSC2 authors note that speaker overlap between sets ``is not fully guaranteed'' for some sources~\citep{mussakhojayeva2022ksc2}. We therefore filter Train against Test and Dev before sampling 100\,h.

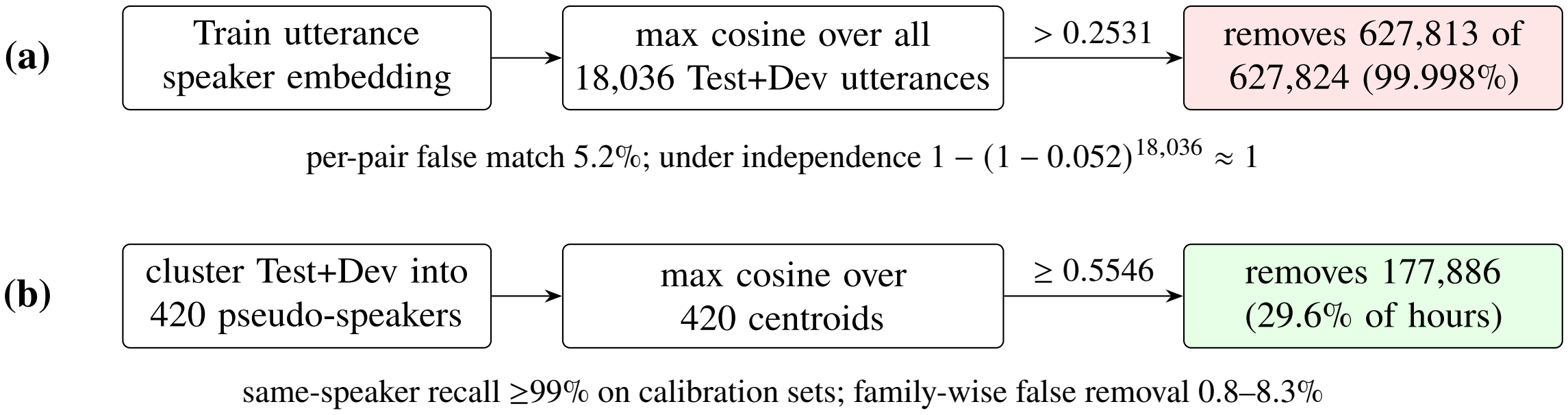
\begin{figure}[t]
\centering
\begin{tikzpicture}[>=Stealth,font=\small,box/.style={draw,rounded corners=2pt,align=center,minimum height=10mm,text width=#1},box/.default=33mm]
\node[font=\bfseries] at (-1.3,0) {(a)};
\node[box] (a1) at (1.4,0) {Train utterance\\speaker embedding};
\node[box=40mm] (a2) at (6,0) {max cosine over all\\18,036 Test+Dev utterances};
\node[box=34mm,fill=red!10] (a3) at (11.7,0) {removes 627,813 of\\627,824 (99.998\%)};
\draw[->] (a1)--(a2); \draw[->] (a2)--node[above,font=\footnotesize]{$>0.2531$}(a3);
\node[font=\footnotesize] at (6,-0.95) {per-pair false match 5.2\%; under independence $1-(1-0.052)^{18{,}036}\approx 1$};
\node[font=\bfseries] at (-1.3,-2.3) {(b)};
\node[box] (b1) at (1.4,-2.3) {cluster Test+Dev into\\420 pseudo-speakers};
\node[box=40mm] (b2) at (6,-2.3) {max cosine over\\420 centroids};
\node[box=34mm,fill=green!10] (b3) at (11.7,-2.3) {removes 177,886\\(29.6\% of hours)};
\draw[->] (b1)--(b2); \draw[->] (b2)--node[above,font=\footnotesize]{$\ge0.5546$}(b3);
\node[font=\footnotesize] at (6,-3.25) {same-speaker recall $\ge$99\% on calibration sets; family-wise false removal 0.8--8.3\%};
\end{tikzpicture}
\caption{Label-free speaker filtering. (a) Comparing each training utterance with every test utterance turns a 5.2\% per-pair false-match rate into near-certain removal. (b) Comparing with pseudo-speaker centroids keeps the number of comparisons small and the removal calibrated.}
\label{fig:split}
\end{figure}
\paragraph{The obvious filter fails.} Figure~\ref{fig:split} summarises both filters. We embedded every utterance with an ECAPA-TDNN speaker model~\citep{desplanques2020ecapa,ravanelli2021speechbrain}. We calibrated a same-speaker threshold on labelled sets (LibriSpeech dev and test~\citep{panayotov2015librispeech}, and a Russian read-speech corpus~\citep{openslr96ruls}).
\begin{itemize}\setlength\itemsep{0pt}
\item \textbf{Threshold:} 0.2531, giving 99\% same-speaker recall per pair, at which different speakers match at 5.2\% per pair.
\item \textbf{Filter:} remove a Train utterance if its maximum cosine against any of the 18,036 Test and Dev utterances exceeds the threshold.
\item \textbf{Result:} it removed 627,813 of 627,824 Train utterances. With 18,036 comparisons per utterance, the family-wise false-match rate approaches one. The Train pool's median maximum cosine was 0.549, against a different-speaker 99th percentile of about 0.35.
\end{itemize}
We recorded this as a failure before any training.

\paragraph{Centroid filter.} The replacement first groups Test and Dev into pseudo-speakers:
\begin{itemize}\setlength\itemsep{0pt}
\item \textbf{Clustering:} agglomerative, average linkage. The merge distance (0.63) is the largest value with cluster purity $\ge 0.99$ on the labelled sets.
\item \textbf{Removal rule:} remove a Train utterance if its cosine to any cluster centroid is at least 0.5546. That threshold gives $\ge 99\%$ same-speaker recall on the calibration sets, and 0.960 and 0.987 on two held-out labelled sets.
\item \textbf{Result:} 420 pseudo-speakers. The filter removed 177,886 utterances (344.3\,h, 29.6\% of Train hours).
\item \textbf{False removal:} on the labelled sets with 420 centroids, the estimated family-wise false-removal rate is 2.0--8.3\% under independence and 0.8--3.6\% measured directly. The KSC2 \emph{tts} domain has no Test or Dev speakers, so its 19.0\% removal rate is a direct estimate of over-removal on this corpus. Over-removal shrinks the pool but does not make the split less clean.
\end{itemize}
Of the 819.1\,h that remained, 1,800 utterances (7.5\,h) were ineligible for training: 1,148 outside the training duration bounds, 650 whose transcript is longer than the CTC output allows, and 2 with characters outside the vocabulary. From the remaining 811.6\,h we sampled 100.001\,h (55,430 utterances) with a fixed seed. 342 training sentences share their normalised text with a Test sentence; we report this and do not filter it.

\paragraph{Long recordings.} We concatenated Test utterances with 0.3\,s of digital silence into $12\times5$, $4\times15$ and $2\times30$\,min recordings, 60\,min of audio per length.

\subsection{Training and evaluation}
Training is identical for every row:
\begin{itemize}\setlength\itemsep{0pt}
\item \textbf{Optimiser:} AdamW ($\beta = 0.9, 0.98$, weight decay $10^{-3}$); peak learning rate $10^{-3}$, 1,000 warm-up steps, cosine decay to $10^{-5}$; gradient clipping at 1.0; bf16.
\item \textbf{Batches:} at most 40,000 input frames.
\item \textbf{Augmentation:} SpecAugment~\citep{park2019specaugment}.
\item \textbf{Schedule:} exactly 12,000 steps, seeds 0 and 1, one H100 80GB per run.
\end{itemize}
Appendix~\ref{app:hparams} lists the rest.

Before training, every row ran an 8-utterance overfit check, with pass meaning 0.00\% WER after 400 steps. A, B and C passed. D failed at 400 and at 2,000 steps, and passed without dropout. E failed in all three settings. Per a deviation recorded before their training, D and E were trained under the unchanged protocol, and their numbers carry a mark.

\paragraph{Scoring.} We report greedy CTC decoding of the final checkpoint, with no language model, after one text normaliser shared by every row. We also decoded with CTC prefix beam search (width 16, no LM); it changes means by at most 0.7 points (Appendix~\ref{app:more}). Long recordings are decoded two ways:
\begin{itemize}\setlength\itemsep{0pt}
\item \textbf{Full-sequence:} one forward pass, for every row.
\item \textbf{Windowed:} 30\,s windows with a 20\,s hop, keeping each window's central 20\,s, for the bidirectional rows.
\end{itemize}
Kazakh is agglutinative and we decode without a lexicon or LM, so WER is high relative to CER; we report both.

\paragraph{Efficiency.} We measured random-initialised encoders on one H100 80GB:
\begin{itemize}\setlength\itemsep{0pt}
\item \textbf{Settings:} batch 1, bf16. Each row uses its fused kernel: FlashAttention varlen through PyTorch~\citep{dao2024flashattention}, the \ark{} reference Triton kernels, and \texttt{mamba\_ssm}.
\item \textbf{Lengths and repeats:} 1, 5, 15 and 30\,min; 3 separate processes per measurement.
\item \textbf{Streaming:} 1.28\,s chunks, carrying each row's exact cache or state. C uses a growing KV cache. D and E use the reference state interfaces, which accept one token per call after the first chunk, in eager mode without CUDA graphs.
\item \textbf{Streaming check:} on a 300\,s Test recording, streaming and full-sequence outputs agree, with identical fp32 greedy transcripts for C and D.
\end{itemize}

% ------------------------------------------------------------------
\section{Results}
\label{sec:results}

\subsection{Accuracy on short clips}
Table~\ref{tab:short} gives final-step WER.

\textbf{Routed memory against its own control.} The cleanest comparison is C against D: same shell, same recipe, only the mixer differs. Routed memory raised WER from 65.76\% to 68.69\%, a 2.93-point gap against seed spreads of 0.12 and 0.80. CER rose from 22.9\% to 27.8\%. Paired over the 9,351 test utterances, the difference holds in each seed: a paired bootstrap (2,000 resamples) gives D$-$C $=$ $+$2.6 points (95\% interval 2.3--2.9) for seed 0 and $+$3.3 (3.0--3.6) for seed 1. D made more errors than C on 3,666 utterances and fewer on 2,620 in seed 0 (3,819 and 2,584 in seed 1). We give these counts descriptively: utterances cluster by speaker and domain, so the effective sample size is well below 9,351, and both the counts and the utterance-level bootstrap overstate precision. Neither captures training variance, which two seeds bound only loosely. Sentence-level McNemar has no power here: about 105 utterances are fully correct for either model.

\textbf{The router behaved as designed.} The auxiliary alignment loss fell from 0.016 to 0.0014, the budget multiplier rose from 0.10 to 0.65, and the realised folded fraction stayed between 0.893 and 0.901 from step 3,000 in both seeds (target 0.9). So the routed row trained with the intended split between exact and folded memory. It did fail the 8-utterance overfit check with dropout and pass it without (Section~\ref{sec:design}); we have not run D without dropout at full length.

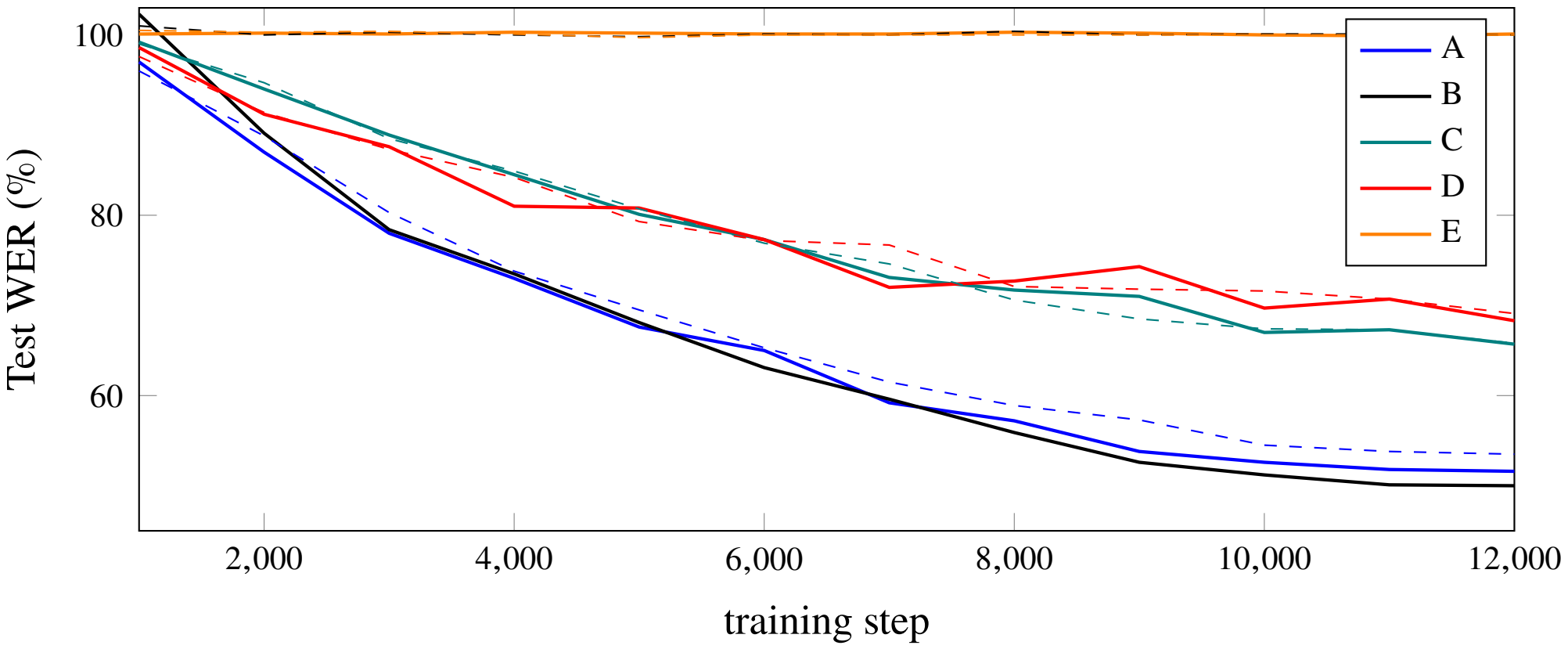
\begin{figure}[t]
\centering
\begin{tikzpicture}
\begin{axis}[width=0.8\textwidth,height=6cm,xlabel={training step},ylabel={Test WER (\%)},
 xmin=1000,xmax=12000,ymin=45,ymax=103,legend style={font=\scriptsize,at={(0.98,0.98)},anchor=north east,cells={anchor=west}},
 tick label style={font=\scriptsize},label style={font=\small},scaled x ticks=false,xtick={2000,4000,6000,8000,10000,12000}]
\addplot[blue,thick] coordinates {(1000,97.0)(2000,87.0)(3000,78.0)(4000,73.0)(5000,67.6)(6000,65.0)(7000,59.2)(8000,57.2)(9000,53.8)(10000,52.6)(11000,51.8)(12000,51.6)};
\addlegendentry{A}
\addplot[black,thick] coordinates {(1000,102.3)(2000,89.1)(3000,78.4)(4000,73.5)(5000,68.1)(6000,63.1)(7000,59.6)(8000,55.9)(9000,52.6)(10000,51.2)(11000,50.1)(12000,50.0)};
\addlegendentry{B}
\addplot[teal,thick] coordinates {(1000,99.2)(2000,94.0)(3000,88.9)(4000,84.5)(5000,80.1)(6000,77.3)(7000,73.1)(8000,71.7)(9000,71.0)(10000,67.0)(11000,67.3)(12000,65.7)};
\addlegendentry{C}
\addplot[red,thick] coordinates {(1000,98.6)(2000,91.2)(3000,87.6)(4000,81.0)(5000,80.8)(6000,77.3)(7000,72.0)(8000,72.7)(9000,74.3)(10000,69.7)(11000,70.7)(12000,68.3)};
\addlegendentry{D}
\addplot[orange,thick] coordinates {(1000,100.1)(2000,100.2)(3000,100.1)(4000,100.3)(5000,100.2)(6000,100.1)(7000,100.1)(8000,100.3)(9000,100.2)(10000,100.0)(11000,99.9)(12000,100.1)};
\addlegendentry{E}
\addplot[blue,dashed,forget plot] coordinates {(1000,96.0)(2000,88.8)(3000,80.3)(4000,73.8)(5000,69.5)(6000,65.3)(7000,61.5)(8000,58.9)(9000,57.3)(10000,54.5)(11000,53.8)(12000,53.5)};
\addplot[black,dashed,forget plot] coordinates {(1000,101.0)(2000,100.0)(3000,100.3)(4000,100.0)(5000,99.8)(6000,100.1)(7000,100.0)(8000,100.4)(9000,100.0)(10000,100.1)(11000,100.1)(12000,100.0)};
\addplot[teal,dashed,forget plot] coordinates {(1000,99.0)(2000,94.7)(3000,88.5)(4000,84.9)(5000,80.7)(6000,76.9)(7000,74.6)(8000,70.6)(9000,68.5)(10000,67.4)(11000,67.3)(12000,65.8)};
\addplot[red,dashed,forget plot] coordinates {(1000,97.6)(2000,91.4)(3000,87.3)(4000,84.2)(5000,79.3)(6000,77.2)(7000,76.7)(8000,72.1)(9000,71.8)(10000,71.6)(11000,70.7)(12000,69.1)};
\addplot[orange,dashed,forget plot] coordinates {(1000,100.5)(2000,100.3)(3000,100.4)(4000,100.1)(5000,99.7)(6000,100.0)(7000,100.0)(8000,100.0)(9000,100.0)(10000,100.0)(11000,100.0)(12000,100.0)};
\end{axis}
\end{tikzpicture}
\caption{Greedy Test WER every 1,000 steps (solid: seed 0, dashed: seed 1). Curves that leave the plateau are still falling at step 12,000.}
\label{fig:curves}
\end{figure}

\textbf{Training curves.} Per step (Figure~\ref{fig:curves}), D was ahead of C up to step 4,000 in both seeds, by up to 3.5 points; the two were within 2.1 points either way at steps 5,000--7,000; and D was behind from step 8,000 in both seeds, ending 2.6 and 3.3 points behind. Every curve that left the plateau was still falling at step 12,000, so none of these models is converged. Equal steps is not equal compute: each D step costs about twice a C step. Table~\ref{tab:eqc} traces the matched-compute pair shown in Figure~\ref{fig:gpuh}. Logged GPU-hours are wall-clock time since the start of each run on its own H100, including the periodic test evaluations. They are approximate: the same configuration logged 0.319 and 0.391 GPU-hours on two machines. We therefore pair C's final checkpoint with the last D checkpoint whose logged GPU-hours do not exceed it (an approximate, not exact, match), and also interpolate D linearly between that checkpoint and the next. In seed 0, D was at 80.8\% (interpolated 80.5\%) where C finished at 65.7\%; in seed 1, 79.3\% at 0.340 GPU-hours (interpolated 77.4\% at 0.391) against 65.8\%. Within the compute range both rows logged (D's checkpoints at steps 1,000--5,000 in both seeds), every D checkpoint has a higher WER than C's WER interpolated at the same logged GPU-hours. We make no claim beyond that range.

\begin{table}[t]
\centering\small
\caption{Matched-compute pairs from the logs (\texttt{anc/tables/checkpoints.csv}). D (pair): last D checkpoint with logged GPU-hours at or below C's final value. D (interp.): linear interpolation of D's WER at C's final GPU-hours between D's checkpoints at steps 5,000 and 6,000.}
\label{tab:eqc}
\setlength\tabcolsep{4pt}
\begin{tabular}{@{}lccccc@{}}
\toprule
 & \multicolumn{2}{c}{C final checkpoint} & \multicolumn{2}{c}{D (pair)} & D (interp.) \\
\cmidrule(lr){2-3}\cmidrule(lr){4-5}
Seed & step, GPU-h & WER & step, GPU-h & WER & WER at C's GPU-h \\
\midrule
0 & 12,000, 0.3191 & 65.7 & 5,000, 0.3149 & 80.8 & 80.5 \\
1 & 12,000, 0.3906 & 65.8 & 5,000, 0.3396 & 79.3 & 77.4 \\
\bottomrule
\end{tabular}
\end{table}

\textbf{Causal vs bidirectional.} The bidirectional rows were more accurate than every causal row. The bidirectional Transformer reached a mean of 52.6\% WER (15.3\% CER) over its two seeds.

\textbf{Runs that never trained.} Three of ten runs stayed on the blank-only CTC plateau for all 12,000 steps, with training loss near 2.9 and WER near 100\%: both Mamba-2 seeds, and seed 1 of the bidirectional Conformer. The Conformer's seed 0 gave the best WER of the study (50.0\%). Mamba-2's failure is consistent with its overfit check, which it failed even without dropout. The Conformer failure shows that this recipe, a peak learning rate of $10^{-3}$ reached after 1,000 warm-up steps, is close to the edge of stability for more than one family. We did not tune it (Section~\ref{sec:limits}).

\begin{table}[t]
\centering\small
\caption{Short-clip WER (\%, $\downarrow$) on KSC2 Test (9,351 utterances, 104,244 words): final step, greedy CTC, no LM, $n=2$ seeds. $\ast$: failed the 8-utterance overfit check; trained under the unchanged protocol. $\dagger$: run stayed on the blank-only plateau.}
\label{tab:short}
\setlength\tabcolsep{3.5pt}
\begin{tabular}{@{}lrrrrr@{}}
\toprule
Row & seed 0 & seed 1 & mean & spread & CER \\
\midrule
A Transformer & 51.6 & 53.5 & 52.6 & 1.8 & 15.3 \\
B Conformer & 50.0 & 100.0$^\dagger$ & 75.0 & 50.0 & 50.7 \\
\midrule
C Conformer, causal & 65.7 & 65.8 & 65.8 & 0.1 & 22.9 \\
D \ark{} in C$^\ast$ & 68.3 & 69.1 & 68.7 & 0.8 & 27.8 \\
E Mamba-2 in C$^\ast$ & 100.1$^\dagger$ & 100.0$^\dagger$ & 100.0 & 0.1 & 90.8 \\
\bottomrule
\end{tabular}
\end{table}

\subsection{Long recordings}
Table~\ref{tab:long} gives WER on the long recordings.

\textbf{Full-sequence decoding.} It failed for every causal row and for the bidirectional Transformer, at 98.5--100\% WER. These encoders emit almost nothing beyond the utterance lengths seen in training (at most 20\,s). Routed memory did not change this: D and C are within 0.3 points of each other at every length. Only the bidirectional Conformer's trained seed produced usable full-sequence output (70.1--73.4\%).

\textbf{Windowed decoding.} It recovers the bidirectional rows: 64--67\% for the Transformer and 60--63\% for the Conformer's seed 0, close to their short-clip WER.

\textbf{What this means for the comparison.} The long-recording comparison measures length generalisation, which none of the causal rows had. It does not measure the memory mechanisms.

\begin{table}[t]
\centering\small
\caption{WER (\%, $\downarrow$) on concatenated KSC2 Test recordings, 60\,min of audio per length; mean of 2 seeds (seed 0 / seed 1 for B). Full: one forward pass. Win.: 30\,s windows, 20\,s hop. $\ast$, $\dagger$ as in Table~\ref{tab:short}.}
\label{tab:long}
\setlength\tabcolsep{3.2pt}
\begin{tabular}{@{}llrrr@{}}
\toprule
Row & Mode & 5 min & 15 min & 30 min \\
\midrule
A & full & 100.0 & 100.0 & 100.0 \\
A & win. & 66.3 & 64.1 & 66.7 \\
B (s0 / s1$^\dagger$) & full & 70.1 / 99.9 & 70.7 / 99.9 & 73.4 / 99.9 \\
B (s0 / s1$^\dagger$) & win. & 62.9 / 99.9 & 60.4 / 99.9 & 62.7 / 99.9 \\
\midrule
C & full & 98.5 & 99.4 & 99.9 \\
D$^\ast$ & full & 98.7 & 99.5 & 99.8 \\
E$^{\ast\dagger}$ & full & 100.0 & 100.0 & 100.0 \\
\bottomrule
\end{tabular}
\end{table}

\subsection{Throughput and memory}
\begin{figure}[t]
\centering
\begin{tikzpicture}
\begin{axis}[name=left,width=0.42\textwidth,height=4.4cm,xlabel={minutes},ylabel={aud.\,s / s (full)},
 xmode=log,log basis x=10,xtick={1,5,15,30},xticklabels={1,5,15,30},ymin=0,
 tick label style={font=\scriptsize},label style={font=\scriptsize},scaled y ticks=false,
 yticklabel style={/pgf/number format/fixed,/pgf/number format/1000 sep={,}},
 legend style={font=\tiny,at={(0.5,1.03)},anchor=south,legend columns=5}]
\addplot[blue,mark=*,mark size=1pt] coordinates {(1,5472)(5,19161)(15,14143)(30,9198)}; \addlegendentry{A}
\addplot[black,mark=*,mark size=1pt] coordinates {(1,2989)(5,12959)(15,13019)(30,9626)}; \addlegendentry{B}
\addplot[teal,mark=*,mark size=1pt] coordinates {(1,3024)(5,13306)(15,15758)(30,12858)}; \addlegendentry{C}
\addplot[red,mark=*,mark size=1pt] coordinates {(1,1388)(5,6377)(15,16389)(30,17509)}; \addlegendentry{D}
\addplot[orange,mark=*,mark size=1pt] coordinates {(1,2168)(5,9638)(15,23182)(30,25819)}; \addlegendentry{E}
\end{axis}
\begin{axis}[at={(left.east)},anchor=west,xshift=1.5cm,width=0.42\textwidth,height=4.4cm,xlabel={minutes},ylabel={GiB (streaming)},
 xmode=log,log basis x=10,xtick={1,5,15,30},xticklabels={1,5,15,30},ymin=0,
 tick label style={font=\scriptsize},label style={font=\scriptsize},
 legend style={font=\tiny,at={(0.5,1.03)},anchor=south,legend columns=3}]
\addplot[teal,mark=*,mark size=1pt] coordinates {(1,0.177)(5,0.297)(15,0.594)(30,1.046)}; \addlegendentry{C}
\addplot[red,mark=*,mark size=1pt] coordinates {(1,0.167)(5,0.236)(15,0.406)(30,0.663)}; \addlegendentry{D}
\addplot[orange,mark=*,mark size=1pt] coordinates {(1,0.157)(5,0.172)(15,0.207)(30,0.261)}; \addlegendentry{E}
\end{axis}
\end{tikzpicture}
\caption{Left: full-sequence throughput against recording length. Right: streaming peak memory (including about 0.107\,GiB of input audio held on the GPU at 30\,min for every row). H100, batch 1.}
\label{fig:eff}
\end{figure}
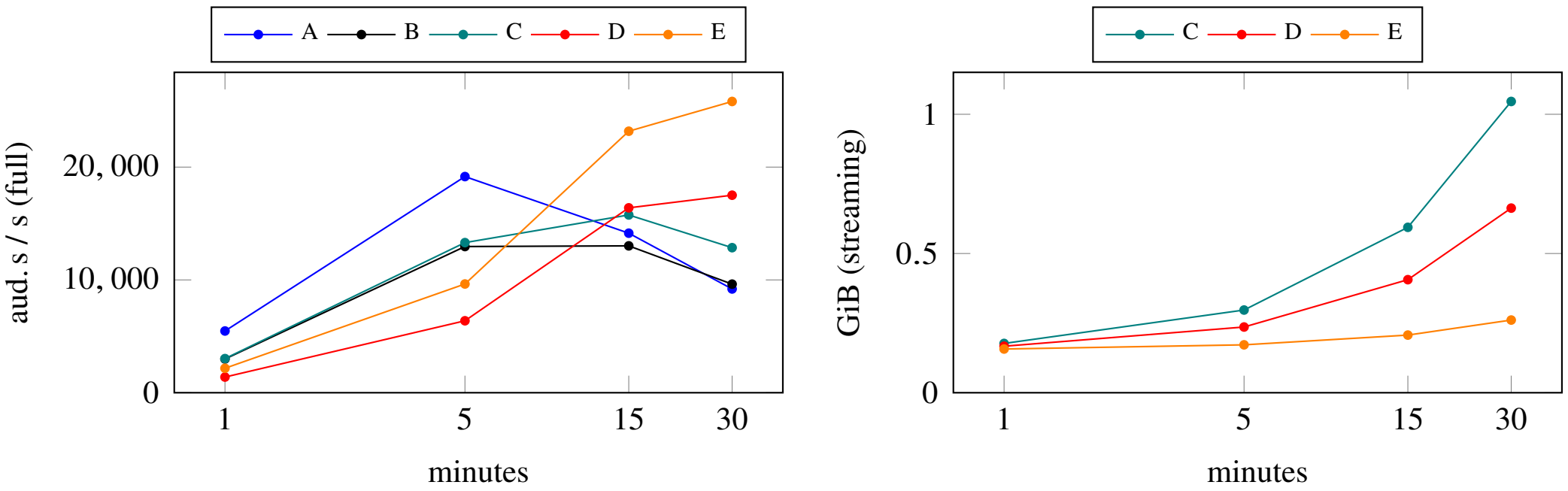

Table~\ref{tab:eff} and Figure~\ref{fig:eff} give the efficiency measurements.

\textbf{Full-sequence throughput.} At 1\,min, routed memory was the slowest row (1,388 audio seconds per second, against 3,024 for C). From 15\,min it overtook both Conformers, and at 30\,min it reached 17,509 against 12,858 (C) and 9,626 (B). Mamba-2 was faster still (25,819).

\textbf{Full-sequence memory.} Peak memory was identical across rows to within 1.3\,MB (6.14\,GiB at 30\,min). At batch 1, the output of the shared convolutional frontend dominates, so the mixers do not show.

\textbf{Streaming.} Memory separates the families. C's KV cache grows to 1.046\,GiB at 30\,min. D holds 0.663\,GiB, since the reference cache preallocates slots for the whole stream. E stays nearly flat at 0.261\,GiB. Throughput reverses the order: 62.8 audio seconds per second for C, which attends each chunk in parallel against its cache, 5.6 for E and 2.1 for D. Median per-chunk latency was about 20\,ms for C, 225--231\,ms for E and 582--622\,ms for D. The gap for D and E is a property of the reference one-token-per-call decode loops in eager mode, not a measurement of the mixers; a chunk-parallel or CUDA-graph decode path could narrow it, and we did not build one. The streaming memory difference likewise reflects the reference cache policy, which preallocates for the stream length; we did not measure beyond 30\,min. Full-sequence peak memory does not separate the mixers at batch 1 at all.

\begin{table}[t]
\centering\small
\caption{Batch-1 inference on one H100 80GB, bf16, random-initialised weights, mean of 3 processes. Full: audio seconds per wall second ($\uparrow$). Streaming: 1.28\,s chunks; throughput ($\uparrow$) and peak allocated memory ($\downarrow$).}
\label{tab:eff}
\setlength\tabcolsep{3pt}
\begin{tabular}{@{}lrrrrr@{}}
\toprule
 & \multicolumn{2}{c}{Full (aud.\,s/s)} & \multicolumn{3}{c}{Streaming, 30 min} \\
\cmidrule(lr){2-3}\cmidrule(lr){4-6}
Row & 1 min & 30 min & aud.\,s/s & GiB & lat.\,(ms) \\
\midrule
A & 5,472 & 9,198 & -- & -- & -- \\
B & 2,989 & 9,626 & -- & -- & -- \\
C & 3,024 & 12,858 & 62.8 & 1.046 & $\approx$20 \\
D & 1,388 & 17,509 & 2.1 & 0.663 & 582--622 \\
E & 2,168 & 25,819 & 5.6 & 0.261 & 225--231 \\
\bottomrule
\end{tabular}
\end{table}

\subsection{Training cost}
Table~\ref{tab:cost} gives training cost per seed. Routed memory was the most expensive row to train: 0.744 GPU-hours per seed, 2.10$\times$ the causal Conformer and 1.50$\times$ Mamba-2. At batch 1 and 30\,min, its training step was the second fastest, but it used the most memory (42.8\,GiB against 38.7 for C; Appendix~\ref{app:more}). The whole study, including timing, data preparation and idle machine time, used 13.8 machine-hours on H100 and A100 GPUs (\$80.71 at list spot prices).

\begin{table}[t]
\centering\small
\caption{Training cost per seed (12,000 steps, one H100 80GB), mean of 2 seeds.}
\label{tab:cost}
\begin{tabular}{@{}lrrrrr@{}}
\toprule
 & A & B & C & D & E \\
\midrule
GPU-h & 0.217 & 0.330 & 0.355 & 0.744 & 0.495 \\
ratio to C & 0.61 & 0.93 & 1.00 & 2.10 & 1.39 \\
\bottomrule
\end{tabular}
\end{table}

% ------------------------------------------------------------------
\section{The registered decision rule, and how it failed}
\label{sec:decision}

\subsection{Rules}
\textbf{Tie and beat.} Seed spread is the maximum minus the minimum over seeds. A row ties a comparator when the difference of means is within the larger of the two spreads, and beats it when it is better by more than that margin. At long lengths, the routed-memory row is scored in full-sequence mode and the bidirectional Conformer at its better mode.

\textbf{H2 definitions.} An advantage is ``clear'' when the gap in the row's favour at 30\,min exceeds the gap at 1\,min and exceeds the sum of both rows' 3-process spreads. ``Worse beyond run-to-run variance'' on the other measure means that, at some length, the gap against the row exceeds that sum. A pass needs one mode: the protocol states that ``Criterion 2 is met in full-sequence mode (vs B) or in streaming mode (vs C); either mode suffices.''

\textbf{Three-way rule.} It is applied in the order (d), (a), (b), (c). (d), as registered: ``If D and E both pass and D shows no advantage over E beyond spread/variance on either axis: recommend SSM.'' The protocol defines ``D shows an advantage over E'' as D beating E beyond seed spread on WER at any length, or beyond run-to-run variance on memory or throughput at 30 minutes in either mode; \texttt{decide.py} (line 132) tests both. (a) Otherwise, if D passes and E does not beat it, recommend routed memory. (b) Otherwise, if E passes, recommend state-space; in the code (\texttt{anc/code/decide.py}) this branch does not require D to fail, only that (d) and (a) did not apply. (c) Otherwise, recommend attention. Within attention, recommend the Conformer only if it beats the Transformer.

\textbf{Implementation.} The rule was implemented in code before training. We recomputed the outcome with a second, separately written script from the per-run tables; the two agree on every criterion.

\subsection{Outcome as registered}
Tables~\ref{tab:decision} and~\ref{tab:h2} give the outcome. H1 holds for D and E under the literal reading (a degenerate tie) and fails for both under the second reading. H2 fails for both rows: neither mode passes for either row (Table~\ref{tab:h2}). In full-sequence mode, the throughput advantage is voided by memory differences of 0.5--1.4\,MB with zero spread. In streaming mode, the memory advantage is voided by throughput losses of 57--61 audio seconds per second, far beyond the spread of about 6. Branch trace, as coded: (d) and (a) do not apply because D does not pass H2; (b) does not apply because E does not pass H2; (c) applies, so the rule selects attention. Within attention, B does not beat A beyond seed spread, so the rule names the plain Transformer. The registered accuracy test gave no usable answer: with B's failed seed in the mean, a row at 100\% WER ties B, so H1 was run but did not discriminate. Our accuracy conclusion rests on the C--D control pair, which was not the registered hypothesis. The rule text also admits a second reading of the attention bar (the better of A and B); we noticed the ambiguity while training was under way, before any result was seen, and did not amend the text, and we report both readings. Under the second reading, D and E lose at every length, and the selected family is the same. A quality-gated recomputation, not registered, drops B's failed seed: D then loses to B's trained seed at every length (bottom of Table~\ref{tab:decision}).

\begin{table}[t]
\centering\small
\caption{H1, final-step greedy WER (\%) against B at its better mode (clips; windowed at long lengths). Margin = larger seed spread. Bottom row: not registered, B's failed seed removed.}
\label{tab:decision}
\setlength\tabcolsep{4pt}
\begin{tabular}{@{}lrrrrrl@{}}
\toprule
Length & B & margin & D & D result & E & E result \\
\midrule
short & 75.0 & 50.0 & 68.7 & tie & 100.0 & tie \\
5 min & 81.4 & 36.9 & 98.7 & tie & 100.0 & tie \\
15 min & 80.1 & 39.6 & 99.5 & tie & 100.0 & tie \\
30 min & 81.3 & 37.3 & 99.8 & tie & 100.0 & tie \\
\midrule
\multicolumn{7}{@{}l}{Quality-gated (B seed 0 only: 50.0 / 62.9 / 60.4 / 62.7): D and E lose at every length.}\\
\bottomrule
\end{tabular}
\end{table}

\begin{table}[t]
\centering\small
\caption{H2 by mode (\texttt{anc/tables/decision.json}). Gap = advantage of the row over the comparator (memory in GiB, lower is better; throughput in audio s/s). Spread = sum of both rows' 3-process spreads at 30 min. A mode passes if one axis is clear and the other is not worse beyond spread at any length. In each mode the other axis was not clear for D or E.}
\label{tab:h2}
\setlength\tabcolsep{3.5pt}
\begin{tabular}{@{}lllrrcll@{}}
\toprule
Mode (comparator) & Row & Clear axis & Gap 1 min & Gap 30 min (spread) & Clear & Other axis worse at & Mode \\
\midrule
Full-sequence (B) & D & throughput & $-$1,602 & $+$7,883 (130) & yes & memory: 1, 5, 15, 30 min & fail \\
Full-sequence (B) & E & throughput & $-$821 & $+$16,194 (63) & yes & memory: 1, 5, 15, 30 min & fail \\
Streaming (C) & D & memory & $+$0.010 & $+$0.383 (0) & yes & throughput: 1, 5, 15, 30 min & fail \\
Streaming (C) & E & memory & $+$0.020 & $+$0.785 (0) & yes & throughput: 1, 5, 15, 30 min & fail \\
\bottomrule
\end{tabular}
\end{table}

\subsection{How the rule degenerated}
The rule behaved as written, but two of its definitions were weaker than intended.

\textbf{The accuracy criterion stopped discriminating.} The tie margin is the larger seed spread. Once one Conformer seed failed, that margin became 50 points on short clips and 37--40 points on long recordings, so every row ``tied'' the Conformer, including Mamba-2 at 100\% WER.

\textbf{The efficiency criterion turned on a trivial difference.} Full-sequence peak memory has exactly zero spread across processes, so a 1.2\,MB difference counted as ``worse beyond variance''. That difference cancelled a throughput gap of more than 7,800 audio seconds per second.

\textbf{Sensitivity (not registered; full-sequence mode only).} We re-ran the rule with the independent re-implementation (\texttt{anc/code/verify\_arch\_eval.py}), flooring the run-to-run spread at 2\,MB so that sub-megabyte memory differences count as ties. Under the literal reading, D and E then pass H2 through full-sequence mode. Streaming mode still fails for both: a memory tolerance cannot offset their throughput loss. With both rows passing, (d) does not apply as registered and coded: it requires that D show no advantage over E on either axis, and D beats E on WER beyond seed spread at every length. (a) does not apply, because E is better than D at 30 minutes beyond spread on full-sequence throughput. (b) then selects state-space, for a row at 100\% WER. Under an efficiency-only reading of ``advantage'', which is not the registered one, D shows no advantage over E (E is faster at 30 minutes, 25,819 against 17,509 audio seconds per second, and memory is tied within the floor), so (d) would select state-space instead. The selection is the same either way. Under the second reading, H1 fails for D and E and the outcome stays attention. Our accuracy conclusion does not rest on these mechanics: it rests on D against its own control C.

\textbf{Recommendations for rules of this kind.} A decision rule based on seed-spread margins needs a minimum-quality gate on each row, a tolerance floor for metrics with zero measured spread, and enough seeds that one failed run cannot set the margin.

% ------------------------------------------------------------------
\section{Limitations}
\label{sec:limits}
\begin{itemize}\setlength\itemsep{0pt}
\item \textbf{Small models, one language:} about 29M parameters, one language, 100\,h, 12,000 steps and two seeds per row. No model is converged.
\item \textbf{No fixed-ratio control:} \ark{} folds about 90\% of frames. Without a row that folds the same fraction by a fixed rule, with no router and no auxiliary loss, the gap between D and C belongs to the 9:1 setting as much as to learned routing.
\item \textbf{Equal steps, not convergence:} every row is compared at 12,000 steps while still improving, and D led C early in training. The ordering may depend on the step budget; a fixed-compute or converged comparison is the test that would settle it.
\item \textbf{Weak baselines:} the absolute WERs are far above published KSC2 systems (the corpus authors report 15.6\% test WER for a streaming Transformer trained on about 1,128\,h with a character LM~\citep{mussakhojayeva2022ksc2}), so the comparison is between equally undertrained probes, not between competitive systems: the rows that trained have roughly three to four times that error rate (50.0--68.7\% against 15.6\%).
\item \textbf{One untuned recipe:} we used a single recipe for every row and tuned it for none. Three of ten runs did not train, and a different learning-rate schedule could change the Mamba-2 row entirely.
\item \textbf{Overfit check:} D failed the 8-utterance check in its training configuration (with dropout) and passed without it. The router statistics above argue against a broken integration, but a full-length run without dropout is missing.
\item \textbf{Default routing:} routed memory used the reference defaults (target folded fraction 0.9); we did not ablate the budget.
\item \textbf{Efficiency scope:} measured at batch 1 on one GPU type with random weights. Streaming throughput for D and E reflects the published one-token interfaces.
\item \textbf{Long recordings:} the long-recording test is dominated by length generalisation, which none of the causal rows had. A fair long-form comparison needs training on longer segments.
\item \textbf{Speaker filter:} the filter over-removes. Its 19\% removal on a domain with no test speakers bounds the false-removal rate on this corpus.
\end{itemize}

\section{Conclusion}
In one harness, at 12,000 steps and across two seeds, the tested \ark{} configuration was 2.93 WER points worse on KSC2 Test than the causal Conformer it replaced. Within the compute range both rows logged, it was also behind at matched logged GPU-hours. This does not isolate the effect of learned routing: the fixed-ratio control, which folds the same fraction of frames by rule with no router, has not been run. That control, more seeds and training to convergence are the experiments that would change this reading.

\section*{Reproducibility}
The protocol, full hashes, deviation log, per-run and per-checkpoint tables, decision and scoring code are included as ancillary files with this arXiv submission (Appendix~\ref{app:anc}). Environment: PyTorch 2.11.0 (CUDA 12.6), Triton 3.8.0, \ark{} reference commit \texttt{7b07cdf12e7d63f57d88a6fdb3507283ae26d92c}, \texttt{mamba\_ssm} 2.3.2.post1, \texttt{causal-conv1d} 1.7.0, NVIDIA H100 80GB (driver 580.196.07).

\bibliographystyle{plainnat}
\bibliography{refs}

\appendix
\section{Hyperparameters}
\label{app:hparams}
\begin{table}[h]
\centering\small
\begin{tabular}{@{}ll@{}}
\toprule
Features & 80-dim log-mel, global CMVN \\
Subsampling & 2$\times$Conv2d (3$\times$3, stride 2, 256 ch.) \\
Frame rate & 40\,ms \\
Output & CTC, 43 characters + blank \\
Dropout & 0.1 (residual branches, FFN) \\
Optimiser & AdamW (0.9, 0.98), $\epsilon=10^{-8}$, wd $10^{-3}$ \\
LR schedule & peak $10^{-3}$, 1k warm-up, cosine to $10^{-5}$ \\
Steps / batch & 12,000 / $\le$40,000 frames \\
SpecAugment & 2 freq.\ masks ($\le$27), 10 time masks ($\le$5\%) \\
Precision & bf16 autocast; grad clip 1.0 \\
\ark{} & repo defaults; aux.\ alignment weight 0.01; \\
 & target folded fraction 0.9; 10 aux.\ queries \\
Mamba-2 & $d_\text{state}$ 128, $d_\text{conv}$ 4, expand 2, head dim 64 \\
\bottomrule
\end{tabular}
\end{table}

\section{Additional results}
\label{app:more}
\textbf{Beam search.} Prefix beam search (width 16, no LM) means: A 51.9, B 74.7, C 65.2, D 68.1, E 100.1. It does not change the ordering.

\textbf{Training step at 30\,min, batch 1.} Time in seconds: A 2.609, B 2.579, C 2.351, D 2.197, E 2.136. Peak memory in GiB: A 31.2, B 38.7, C 38.7, D 42.8, E 37.2.

\textbf{Decoding consistency.} Off-box greedy decoding from saved log-probabilities matched on-box evaluation exactly for A and E, and differed by 4--9 word errors in 104,244 for the Conformer-shell rows (bf16 numerics under different batch composition). The paired tests in Section~\ref{sec:results} use the on-box hypotheses, whose totals are within 8 word errors of the scored numbers.

\section{Pre-registration evidence}
\label{app:prereg}
The protocol and the split plans were hashed before use; hashes were appended to a timestamped event log (in the ancillary files). The decision code was written before training, as the protocol states, but was not hashed.
\begin{center}\small
\begin{tabular}{@{}lll@{}}
\toprule
Time (UTC) & Document & sha256 (prefix) \\
\midrule
11:45:42 & split plan v1 & \texttt{2c110d89f8cb6ad8} \\
13:54:41 & split plan v2 (before applying it) & \texttt{522228233e316055} \\
14:10:28 & protocol, before any training step & \texttt{62c8fa4c1bc8764a} \\
14:35:55 & protocol + deviation 2 (before D, E training) & \texttt{04f1082ecf228a71} \\
\bottomrule
\end{tabular}
\end{center}
All times are 2026-12-16. Both split plans and the protocol are in the ancillary files. \texttt{sha256sum} reproduces the two split-plan prefixes and the 14:35:55 protocol prefix: the staged protocol is the version that includes deviation 2. The 14:10:28 version was superseded and is not included, so its hash can be checked only against the event log.

\section{Ancillary files}
\label{app:anc}
\begin{center}\footnotesize
\setlength\tabcolsep{4pt}
\begin{tabular}{@{}ll@{}}
\toprule
File (under \texttt{anc/}) & Content \\
\midrule
\texttt{PREREGISTRATION.md} & protocol and decision rules, as hashed at 14:35:55 (Appendix~\ref{app:prereg}) \\
\texttt{split\_plan.md}, \texttt{split\_plan\_v2.md} & speaker-filter plans, as hashed \\
\texttt{split\_check.md} & speaker-filter results \\
\texttt{events.log} & timestamped event log with hashes and deviations \\
\texttt{SHA256SUMS} & full sha256 of every ancillary file \\
\texttt{tables/wer.csv}, \texttt{efficiency.csv}, \texttt{cost.csv} & per-run results \\
\texttt{tables/checkpoints.csv} & per-checkpoint step, WER and logged GPU-hours (Table~\ref{tab:eqc}) \\
\texttt{tables/decision.json}, \texttt{paired\_tests\_C\_vs\_D.json} & rule outcome; paired tests \\
\texttt{code/decide.py}, \texttt{code/verify\_arch\_eval.py} & rule as registered; independent re-implementation \\
\texttt{code/text.py}, \texttt{code/paired\_tests.py}, \texttt{code/train.py} & normaliser and WER; paired tests; training \\
\bottomrule
\end{tabular}
\end{center}

\section{Literature search}
\label{app:search}
{\sloppy Run on 16 December 2026. arXiv (abstract and all-field search): \texttt{all:"attention routing kernels"}; \texttt{abs:Ark AND abs:speech}; \texttt{all:"Not Every Token Deserves Softmax"}; \texttt{abs:"linear attention" AND abs:speech AND (abs:routing OR abs:router OR abs:routed)}; \texttt{abs:"KV cache" AND abs:"speech recognition"}; \texttt{abs:hybrid AND abs:"linear attention" AND abs:"speech recognition"}; \texttt{(abs:routing OR abs:router) AND abs:attention AND abs:"speech recognition"}; \texttt{(abs:Mamba OR abs:"state space") AND abs:hybrid AND abs:attention AND (abs:"speech recognition" OR abs:ASR)}; \texttt{(abs:"mixture-of-depths" OR abs:"token routing") AND (abs:speech OR abs:ASR OR abs:audio)}; and five further variants. GitHub code search: \texttt{2612.06276}, \texttt{goombalab/ark}. Hugging Face: models matching \texttt{ark} with the automatic-speech-recognition filter. Semantic Scholar: title and keyword variants of the above (two queries rate-limited). Google Scholar returned a verification page and was not searched. The closest speech work found was a fixed-ratio hybrid encoder~\citep{krakowski2026gabor}; an unrelated model family named ARK-ASR (arXiv:2605.28139) predates \ark{} and does not use attention routing.\par}

\section{Deviations from the protocol}
All deviations were logged with timestamps before the affected results were seen:
\begin{enumerate}\setlength\itemsep{0pt}
\item \textbf{Speaker filter:} the per-utterance maximum filter was replaced by the centroid filter (Section~\ref{sec:split}).
\item \textbf{Overfit check:} D and E failed it and were trained under the unchanged protocol, with their numbers marked.
\item \textbf{Evaluation bug:} an indexing bug crashed the first A, B and C runs at step 1,000, before any checkpoint was written. They restarted from step 0.
\item \textbf{Preemption:} one D run was preempted and resumed from its step-10,000 checkpoint. The auxiliary-loss sampling is not bit-identical across the resume.
\end{enumerate}

\end{document}